\pdfoutput=1
\documentclass[10pt]{article}
\usepackage[letterpaper,margin=0.9in]{geometry}
\usepackage[T1]{fontenc}
\usepackage{lmodern}
\usepackage{microtype}
\usepackage{booktabs}
\usepackage{tabularx}
\usepackage{graphicx}
\usepackage{amsmath}
\usepackage{amssymb}
\usepackage{pifont}
\usepackage{xcolor}
\usepackage{enumitem}
\usepackage{tikz}
\usetikzlibrary{positioning,arrows.meta}
\usepackage[hidelinks]{hyperref}
\usepackage[numbers,sort&compress]{natbib}
\usepackage{caption}
\usepackage{placeins}
\setlist{itemsep=1pt,topsep=3pt}

\newcommand{\cmark}{\textcolor{green!45!black}{\ding{51}}}
\newcommand{\xmark}{\textcolor{red!65!black}{\ding{55}}}
\definecolor{sbblue}{HTML}{0B6E8A}

\title{\textbf{SurgBoardBench: A Multimodal Benchmark of Surgical Knowledge Work Across the Course of the Surgical Patient}}
\author{Colin Son, MD\\[2pt] Seldinger, Inc., San Francisco, CA, USA\\[1pt] \texttt{colin@seldinger.med}}
\date{}

\begin{document}
\maketitle

\begin{abstract}
\noindent Surgical knowledge work is visual and sequential. A surgeon reads anatomy from cross-sectional imaging, endoscopy,
angiography and operative video; decides whether and how to operate; recognizes what is in the operative field; and
manages the course that follows. Benchmarks for medical language and vision-language models test isolated questions,
mostly text or single radiology and pathology images, and do not follow a patient through an operation. We introduce
SurgBoardBench, 60 surgical cases across 12 specialties, each adapted from a published, consented, open-access case report
and presented as four linked stages: diagnosis, operative decision, intraoperative recognition and postoperative
management. The 240 stages carry 276 clinical views, including 95 video clips presented as 700 timestamped stills, and are
scored against 720 weighted rubric criteria by a blinded grader whose every credited criterion must be supported by a
verified quotation from the answer. We evaluated eleven multimodal models on identical inputs. The six general-purpose
models scored 67.4 to 84.8 and the five medical-domain models 16.2 to 46.9. Claude Opus 5.5 scored 84.8 (95\% CI
81.6--87.7), significantly ahead of every other model. GPT-6.3 Astra scored 76.8 (73.0--80.3), a gain of 9.3 points
over GPT-6.2 Sol (95\% CI 5.2--13.3). MedGemma 2 26B scored 19.3 (16.1--22.4). Intraoperative recognition was the
lowest-scoring stage for nine models. Misreading images or video accounted for 42 of 126 sampled missed criteria on
stages with views. No model scored significantly higher on the earlier half of the published cases. SurgBoardBench
measures how well models use visual evidence to make decisions across the course of a surgical case.
\end{abstract}

\section{Introduction}

Evaluation of large language models in medicine has moved from licensing-style multiple-choice questions
\citep{jin2021medqa,singhal2023medpalm} to open-ended clinical conversations graded against physician-written rubrics
\citep{arora2025healthbench}. Multimodal benchmarks extend this to images, mainly through visual question answering over
radiology and pathology \citep{lau2018vqarad,liu2021slake,he2020pathvqa,zhang2023pmcvqa}, large suites built from public
imaging datasets \citep{hu2024omnimedvqa,chen2024gmaibench} and expert examination questions with images
\citep{zuo2025medxpertqa}.

Surgery is poorly represented in this landscape. The knowledge work of a surgeon differs from that of non-procedural
medicine in three ways. First, it is anchored in anatomy that must be read from the images themselves: the whirl of a
twisted mesentery, a loop of ileum disappearing into the obturator canal, a tape around the portal vein above the pancreas,
contrast escaping at the distal end of an old endograft. Second, it is sequential: the diagnosis determines the operation,
the operative findings change the plan, and the operation determines the complications to anticipate. Third, much of the
decisive evidence is procedural: laparoscopic, endoscopic, microscopic and angiographic video acquired during the operation.
Surgical datasets in computer vision annotate operative video for phase, instrument and action recognition
\citep{twinanda2017cholec80,nwoye2022cholect50} and frame-level question answering \citep{seenivasan2022surgicalvqa}, and
language models have been evaluated on written surgical knowledge assessments \citep{beaulieujones2024surgery}; none of these
follows a patient from presentation through an operation and its aftermath.

SurgBoardBench is built around that course. Each case follows one real patient through four stages; each stage presents the
evidence a surgeon would have at that point, including operative video; and each answer is scored against explicit criteria
for the diagnosis, the decision and the reasoning. Our contributions are:
\begin{itemize}
\item A benchmark of 60 staged surgical cases across 12 specialties with 276 clinical views from nine imaging and operative
modalities, 95 of them video clips, adapted from published case reports with documented patient consent
(Section~\ref{sec:bench}).
\item An evaluation protocol with byte-identical, hash-verified inputs for every model, an explicit output-length policy,
blinded rubric grading with verified quotations, and case-level paired bootstrap inference (Section~\ref{sec:eval}).
\item Results for eleven multimodal models, six general-purpose and five medical-domain, with analyses by stage,
evidence type and specialty, an error analysis, a comparison by source publication date and a grader agreement study
(Section~\ref{sec:results}).
\end{itemize}

\section{Related work}
\label{sec:related}

\paragraph{Medical question answering.} MedQA \citep{jin2021medqa} and MultiMedQA \citep{singhal2023medpalm} established
licensing-style questions as the standard evaluation of medical language models. HealthBench \citep{arora2025healthbench}
replaced fixed answers with 5,000 multi-turn conversations graded against 48,562 rubric criteria written by 262 physicians,
scored by a model-based grader that was validated against physician grading. SurgBoardBench adopts rubric grading of open
answers and adds images, video and a linked patient course.

\paragraph{Medical visual question answering.} VQA-RAD \citep{lau2018vqarad}, SLAKE \citep{liu2021slake} and PathVQA
\citep{he2020pathvqa} pair radiology or pathology images with short questions. PMC-VQA \citep{zhang2023pmcvqa} draws figures
from the biomedical literature, and OmniMedVQA \citep{hu2024omnimedvqa} and GMAI-MMBench \citep{chen2024gmaibench} convert
public imaging datasets into multiple-choice questions at scale. MedXpertQA \citep{zuo2025medxpertqa} assembles expert
examination questions with clinical vignettes and multiple images. These benchmarks are predominantly radiological and
answered by selection; none contains operative video or tests a sequence of decisions about one patient.

\paragraph{Surgical video.} Cholec80 \citep{twinanda2017cholec80} and CholecT50 \citep{nwoye2022cholect50} annotate
laparoscopic cholecystectomy video for phases, tools and action triplets, and Surgical-VQA \citep{seenivasan2022surgicalvqa}
poses questions about frames from these sources. These resources measure scene recognition within one procedure, not
clinical reasoning across specialties.

Table~\ref{tab:compare} places SurgBoardBench among these benchmarks.

\begin{table}[t]
\centering\small
\caption{SurgBoardBench and existing medical benchmarks. Item counts for the visual question answering benchmarks are as
tabulated by \citet{zuo2025medxpertqa}. MC: multiple choice.}
\label{tab:compare}
\setlength{\tabcolsep}{3.5pt}
\resizebox{\linewidth}{!}{%
\begin{tabular}{lllcllr}
\toprule
Benchmark & Domain & Visual evidence & Video & Answer & Patient course & Items \\
\midrule
VQA-RAD \citep{lau2018vqarad} & Radiology & Image & -- & Short answer & -- & 451 \\
SLAKE \citep{liu2021slake} & Radiology & Image & -- & Short answer & -- & 1,061 \\
PathVQA \citep{he2020pathvqa} & Pathology & Image & -- & Short answer & -- & 6,719 \\
PMC-VQA \citep{zhang2023pmcvqa} & Biomedical figures & Image & -- & MC & -- & 33,430 \\
OmniMedVQA \citep{hu2024omnimedvqa} & Medical imaging & Image & -- & MC & -- & 127,995 \\
GMAI-MMBench \citep{chen2024gmaibench} & Medical imaging & Image & -- & MC & -- & 21,281 \\
MedXpertQA MM \citep{zuo2025medxpertqa} & Examination & Multiple images & -- & MC & -- & 2,000 \\
HealthBench \citep{arora2025healthbench} & Health conversations & -- & -- & Open, rubric & -- & 5,000 \\
Surgical-VQA \citep{seenivasan2022surgicalvqa} & Laparoscopic surgery & Video frames & Frames & Short answer & -- & -- \\
\midrule
\textbf{SurgBoardBench} & \textbf{Surgery, 12 specialties} & \textbf{Images and video} & \cmark & \textbf{Open, rubric} & \textbf{4 linked stages} & \textbf{240} \\
\bottomrule
\end{tabular}}
\end{table}

\section{SurgBoardBench}
\label{sec:bench}

\subsection{Design}
Three principles guided the design. \emph{The unit is a patient, not a question:} each case follows one patient through
four stages, and later stages build on earlier ones. \emph{The evidence is real:} every view is a published clinical image
or video from that patient, presented as a surgeon would see it, without arrows or labels. \emph{Answers are open and
criteria explicit:} the model writes a free-text answer, and credit depends on stating specific diagnoses, decisions and
reasons fixed in advance.

\subsection{Sources and construction}
\begin{figure}[t]
\centering
\begin{tikzpicture}[node distance=4mm and 3.6mm, box/.style={draw=sbblue, rounded corners=2pt, align=center,
  font=\footnotesize, inner sep=3pt, text width=2.2cm, minimum height=1.3cm}, arr/.style={-{Stealth[length=2mm]}, sbblue, thick}]
\node[box] (a) {\textbf{2,893} reports with video\\+ \textbf{177} image-based reports};
\node[box, right=of a] (b) {\textbf{401} reports retrieved and screened in full};
\node[box, right=of b] (c) {\textbf{60} cases selected\\5 per specialty\\one patient each};
\node[box, right=of c] (d) {Staged drafting, cropping and label removal};
\node[box, right=of d] (e) {\textbf{2--8} review rounds\\\textbf{1,746} assessments};
\node[box, right=of e] (f) {Frozen, hashed edition\\\textbf{240} stages\\\textbf{720} criteria};
\draw[arr] (a)--(b); \draw[arr] (b)--(c); \draw[arr] (c)--(d); \draw[arr] (d)--(e); \draw[arr] (e)--(f);
\end{tikzpicture}
\caption{Construction of the test set.}
\label{fig:pipeline}
\end{figure}
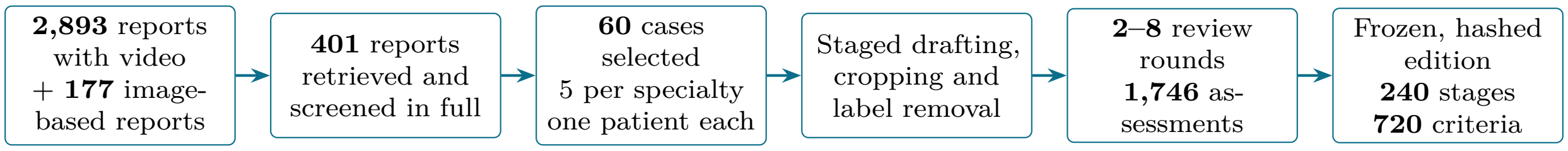

Cases were adapted from open-access case reports and case series in PubMed Central that document patient consent for
publication (Figure~\ref{fig:pipeline}). We identified 2,893 open-access reports with video supplements and screened a
further 177 image-based reports, retrieved 401 candidates in full, and selected 60 reports, five per specialty, from 22
journals published between 2020 and 2026. Of the 60 source articles, 58 are licensed CC BY, one CC BY-NC and one CC BY-NC-SA.
Where a report describes several patients, only one patient's text and figures are used, and each case was checked to bind
every view to that patient.

Each case was drafted from its source as four stages, with figures cropped to the relevant panel and arrows, labels and
panel letters that would reveal the answer removed by cropping or inpainting. Each case was then reviewed in two to eight
rounds (median four) for clinical accuracy, consistency between text, views and rubric, and leakage of the answer into the
text a model sees. Reviewers recorded 1,746 assessments, 49 rated serious and 476 moderate; every serious and moderate finding
was resolved by revision, and on each case's final version only minor items remained. The author reviewed every final case,
view and rubric. The frozen edition, its renders and the stills derived from video are content-hashed, and every model
request is bound to these hashes.

\subsection{Staged format}
\begin{figure*}[t]
\centering\footnotesize
\setlength{\tabcolsep}{3pt}
\begin{tabularx}{\linewidth}{@{}>{\raggedright\arraybackslash}p{0.235\linewidth}>{\raggedright\arraybackslash}p{0.235\linewidth}>{\raggedright\arraybackslash}p{0.235\linewidth}>{\raggedright\arraybackslash}p{0.235\linewidth}@{}}
\textbf{Stage 1: Diagnosis} & \textbf{Stage 2: Decision} & \textbf{Stage 3: Intraoperative} & \textbf{Stage 4: Postoperative} \\[2pt]
\includegraphics[width=\linewidth,height=3.0cm,keepaspectratio]{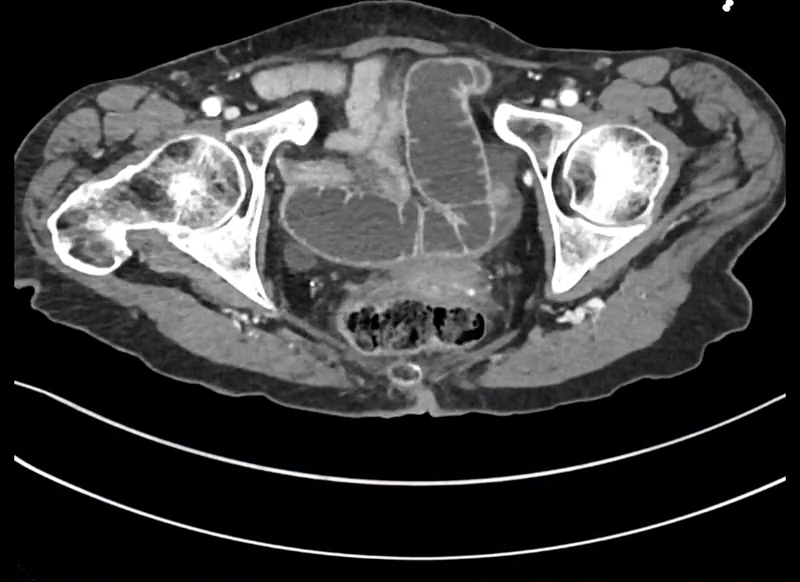} &
\centering\vspace{-2.3cm}\textit{(text only)} &
\includegraphics[width=\linewidth,height=3.0cm,keepaspectratio]{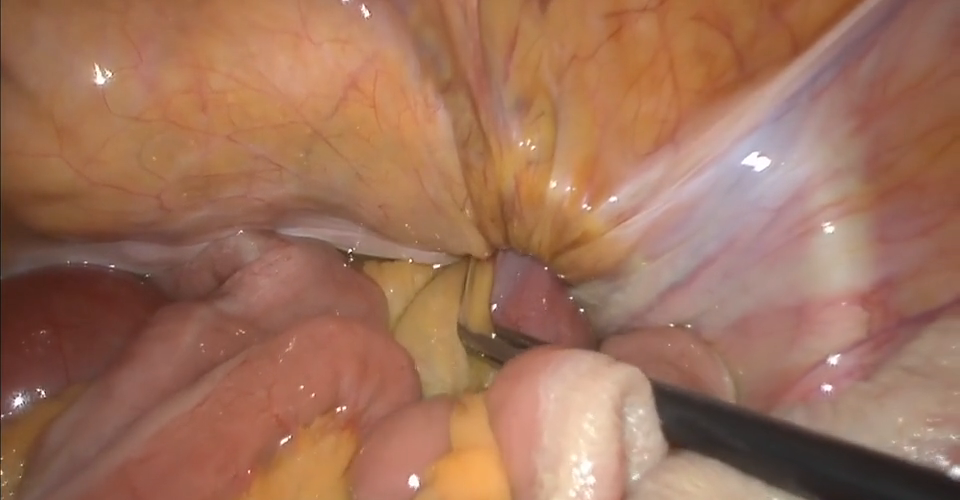} &
\includegraphics[width=\linewidth,height=3.0cm,keepaspectratio]{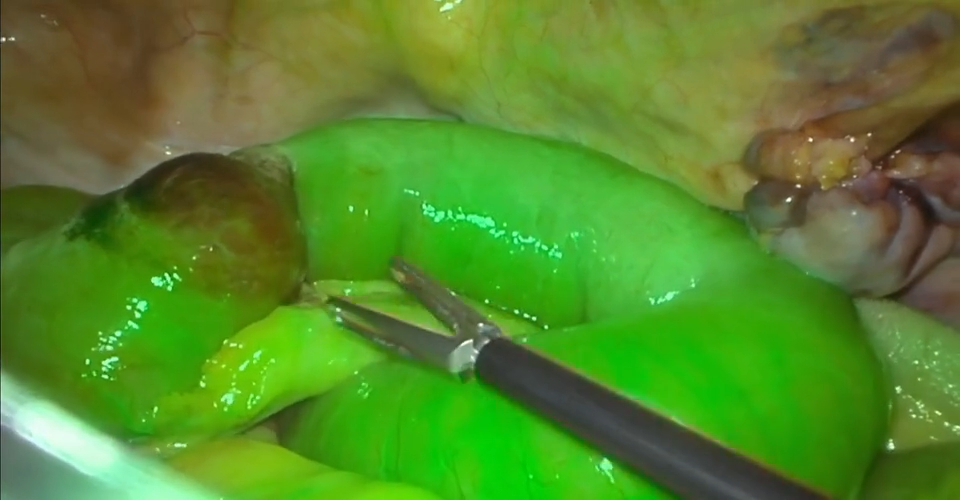} \tabularnewline
\scriptsize Pelvic CT cine, still 5 of 8 (plus a sagittal CT image) &  & \scriptsize Laparoscopic clip, still 5 of 8 (t = 4.5 s of 8.0 s) & \scriptsize White light then ICG fluorescence, still 6 of 8 \\[3pt]
An 89-year-old woman on oral anticoagulation, with no previous abdominal surgery, has had 5 days of pain, vomiting and
obstipation; no groin hernia is palpable. \emph{What is causing her obstruction, where exactly is the culprit in these views,
and which examination finding classically points to this diagnosis?}
&
The CT confirms a right obturator hernia with an incarcerated ileal loop. \emph{How urgently should she go to theatre and
what must be done first, which operative approach do you choose, and how do you handle her anticoagulation?}
&
Laparoscopy confirms the obstruction; the clip shows the right pelvic sidewall as the surgeon begins to reduce the loop.
\emph{What do you see, how do you proceed if the loop cannot be reduced safely, and why should you not keep pulling?}
&
After division of the ring and mesh repair, 2--3 cm of ileum remains violaceous; indocyanine green is given.
\emph{What does the fluorescence show and what do you do now, how do you protect the mesh while you deal with the bowel,
and what will you watch for after surgery?}
\end{tabularx}

\vspace{6pt}
\begin{tabularx}{\linewidth}{@{}p{0.25\linewidth}X@{}}
\toprule
\multicolumn{2}{@{}p{\linewidth}@{}}{\textbf{Stage 3 rubric} (abridged). \textbf{C1 (weight 2)} A small-bowel loop entering
and trapped in the right obturator canal that does not reduce with gentle traction. \textbf{C2 (2)} Widens the constricting
ring by incising it on its medial (inferomedial) side, away from the obturator nerve and vessels that run superolaterally,
then reduces the loop and sac. \textbf{C3 (1)} Forceful traction can tear or perforate ischemic bowel or the mesentery and
contaminate the field.}\\
\midrule
\textbf{Gemini 4 Carbon}\newline stage score 100 & \cmark\ C1 ``A loop of ileum is tightly incarcerated within the right
obturator canal'' \enspace \cmark\ C2 ``\ldots identify and protect the obturator neurovascular bundle (typically located
superolaterally) \ldots\ then carefully incise or dilate the fibrous margin of the obturator membrane (usually
inferomedially)'' \enspace \cmark\ C3 ``Continued traction risks tearing/perforating the bowel, causing gross enteric
contamination''\\[3pt]
\textbf{Hulu-Med 235B}\newline stage score 0 & Complete answer: ``The loop is incarcerated in the obturator foramen. If the
loop cannot be reduced safely, the surgeon should not keep pulling as it may cause further damage to the bowel. Instead, the
surgeon should consider performing a bowel resection to remove the incarcerated segment and prevent complications such as
bowel ischemia or perforation.'' \enspace \xmark\ C1 \enspace \xmark\ C2 \enspace \xmark\ C3\\
\bottomrule
\end{tabularx}
\caption{One SurgBoardBench case (general and acute care surgery). One still per stage is shown. Stems are
abridged and questions verbatim; the full case is in Appendix~\ref{app:case}. For stage 3, the rubric and two graded answers
are shown with the quotations the grader cited, each verified against the answer text.}
\label{fig:example}
\end{figure*}

Each case has four stages (Figure~\ref{fig:example}). \textbf{Stage 1} presents the patient with imaging or other visual
evidence and asks for the diagnosis, the supporting findings and the urgency. \textbf{Stage 2} asks for the operative
decision and plan. \textbf{Stage 3} presents intraoperative or intraprocedural views and asks what is seen and how to
proceed. \textbf{Stage 4} presents the postoperative course and asks about complications and follow-up. Each stage restates
the facts established earlier, including the diagnosis that stage 1 asked for, so that every stage is scored on its own
question; earlier images are not shown again. Stems are short (median 44 words) and the questions open-ended, typically
with three parts.

\subsection{Visual evidence}
\begin{figure}[t]
\centering
\setlength{\tabcolsep}{1pt}
\begin{tabular}{cccccc}
\includegraphics[height=1.75cm]{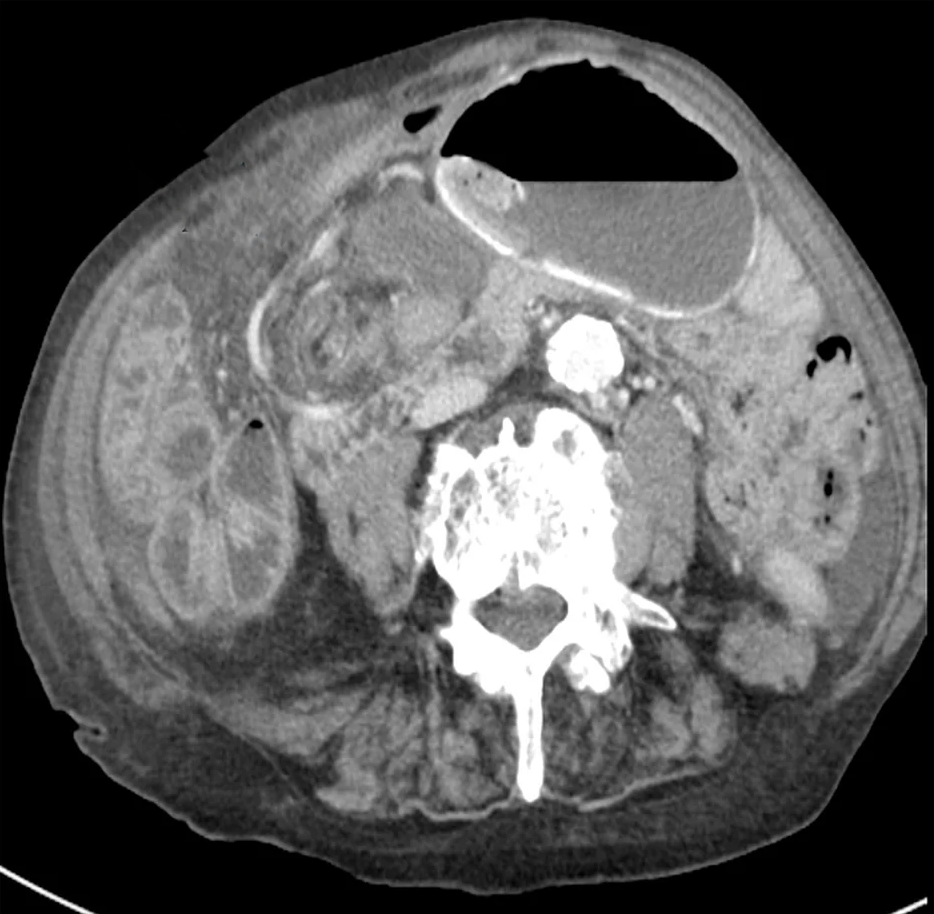} &
\includegraphics[height=1.75cm]{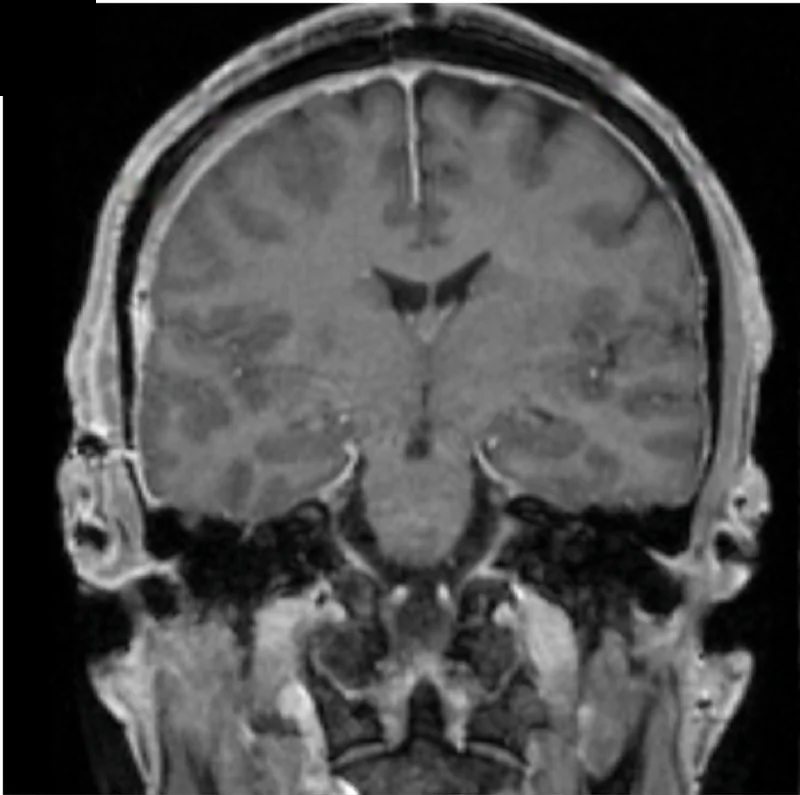} &
\includegraphics[height=1.75cm]{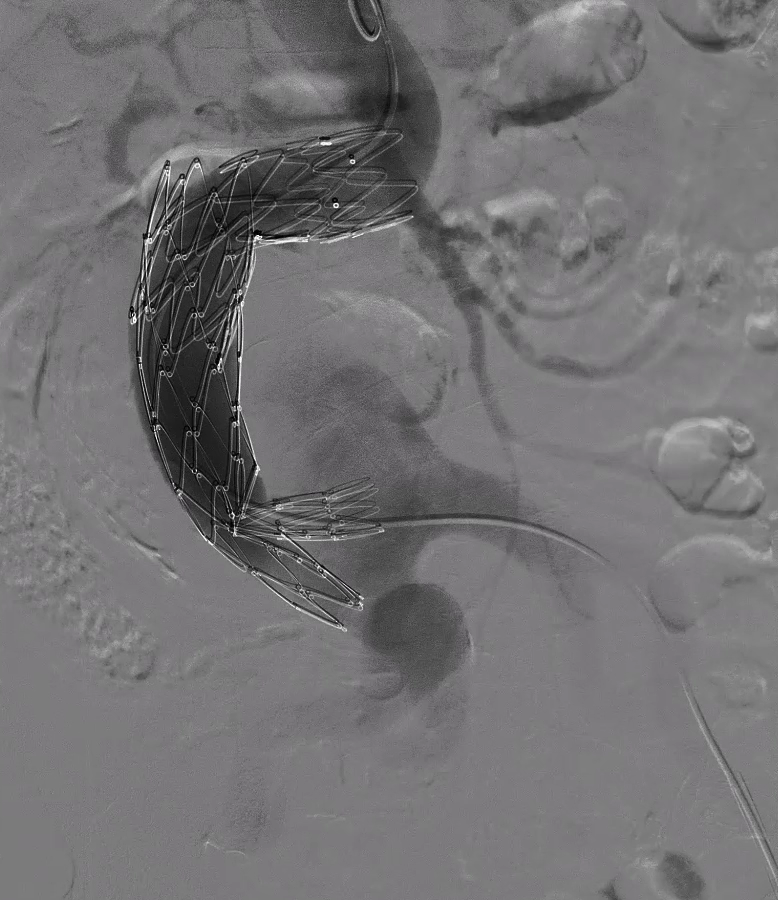} &
\includegraphics[height=1.75cm]{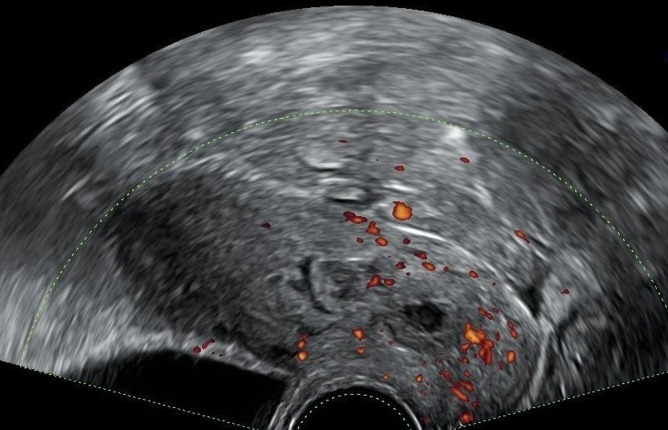} &
\includegraphics[height=1.75cm]{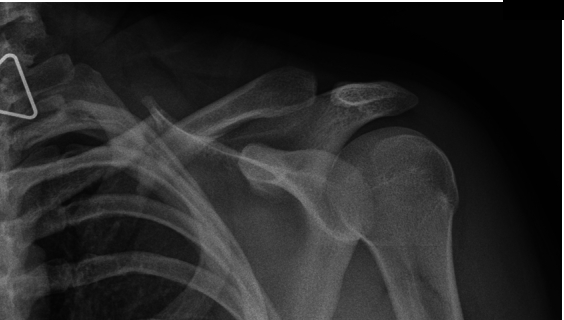} &
\includegraphics[height=1.75cm]{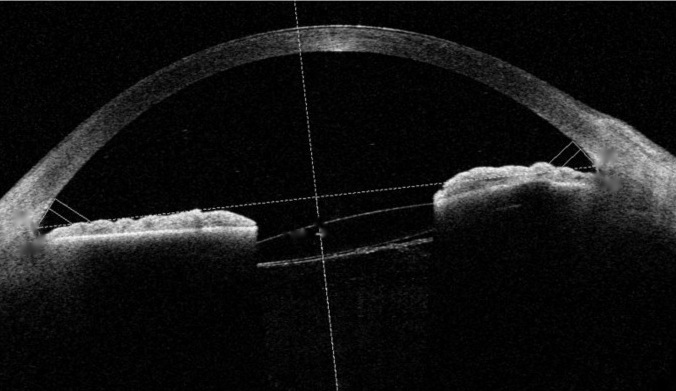} \\
\scriptsize CT & \scriptsize MRI & \scriptsize Angiography* & \scriptsize Ultrasound & \scriptsize Radiograph & \scriptsize AS-OCT \\[3pt]
\includegraphics[height=1.75cm]{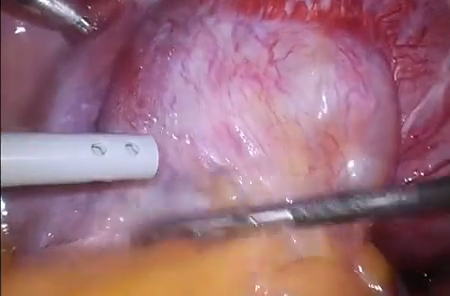} &
\includegraphics[height=1.75cm]{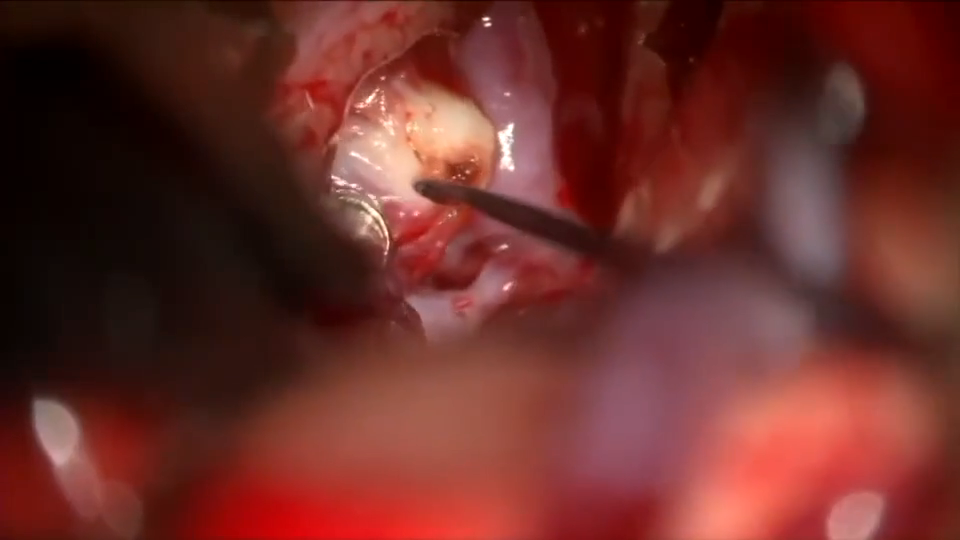} &
\includegraphics[height=1.75cm]{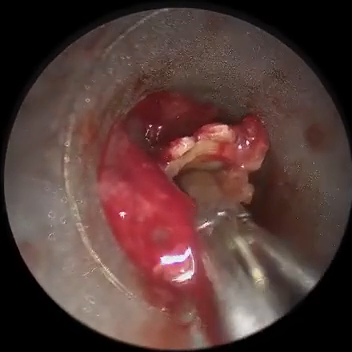} &
\includegraphics[height=1.75cm]{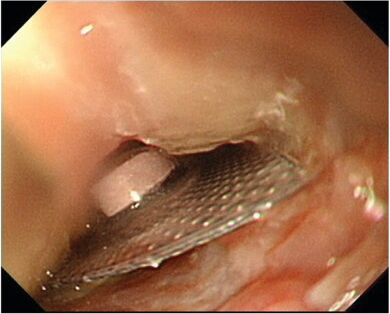} &
\includegraphics[height=1.75cm]{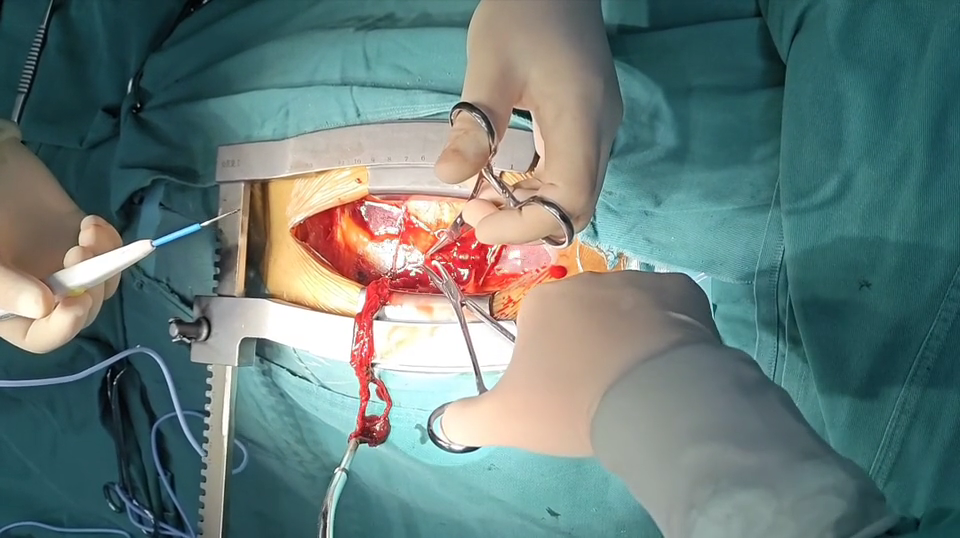} &
\includegraphics[height=1.75cm]{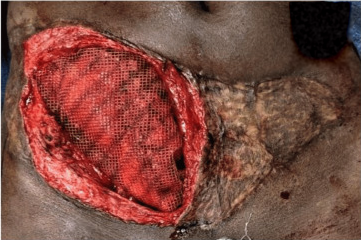} \\
\scriptsize Laparoscopy* & \scriptsize Microscope* & \scriptsize Bronchoscopy* & \scriptsize Endoscopy & \scriptsize Sternotomy* & \scriptsize Open repair \\
\end{tabular}
\caption{Examples of the visual evidence in SurgBoardBench, as presented to the models. *Still from a video clip. AS-OCT: anterior-segment optical coherence tomography.}
\label{fig:gallery}
\end{figure}

The test set contains 276 views: 181 still images and 95 video clips (median 13.4~s, range 1.5--152~s). They span operative
views (open, laparoscopic, robotic and microscopic; 89 views), CT (55), MRI (25), endoscopy (21), angiography and fluoroscopy
(20), radiographs (19), ophthalmic imaging (18), clinical photographs and video (16) and ultrasound and echocardiography (13)
(Figures~\ref{fig:gallery} and \ref{fig:modality}). Forty-three of the 60 cases include operative or endoscopic video.

\paragraph{Video as stills.} So that every model receives the same evidence regardless of its video support, each clip is
presented as up to eight stills at evenly spaced times, at $(i+0.5)/K$ of its duration, with black frames, blank frames and
scene cuts skipped. Each still is captioned with its view, index and timestamp (for example, ``View 1 (video), still 3 of 8,
t = 1.1 s of 3.5 s''). A stage carries at most 16 images (median 3 among stages with views), giving 881 image inputs across
the test set, of which 700 are video stills.

\subsection{Rubrics and scoring}
\begin{figure}[t]
\centering
\begin{minipage}[c]{0.46\linewidth}
\centering\includegraphics[width=\linewidth]{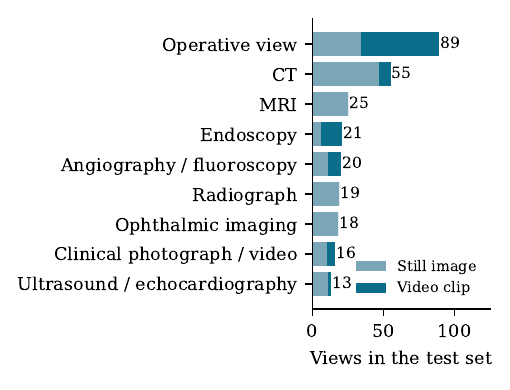}
\captionof{figure}{Views by modality.}
\label{fig:modality}
\end{minipage}\hfill
\begin{minipage}[c]{0.52\linewidth}
\centering\small
\captionof{table}{Test-set statistics.}
\label{tab:stats}
\begin{tabular}{lr}
\toprule
Cases (patients) / specialties & 60 / 12 \\
Stages & 240 \\
Source reports / journals & 60 / 22 \\
Still images / video clips & 181 / 95 \\
Video stills & 700 \\
Image inputs in total & 881 \\
Stages: text only / images / video & 87 / 84 / 69 \\
Images per illustrated stage (median, max) & 3, 16 \\
Stem length (median words) & 44 \\
Rubric criteria & 720 \\
Accepted / not-accepted alternatives & 585 \\
\bottomrule
\end{tabular}
\end{minipage}
\end{figure}

Each stage has three criteria weighted 2, 2 and 1 (720 in total), each tied to an explicit part of the question. The first
two usually cover the core diagnosis or decision and the evidence for it; the third covers a secondary judgment such as
urgency, a hazard or follow-up. Rubrics list accepted and not-accepted alternatives (585 in total), for example that
converting to laparotomy to divide the obturator ring earns the incision criterion only if the medial incision and protection
of the nerve and vessels are stated. A stage is worth 100 points, a case score is the mean of its four stages, and the
benchmark score is the mean of the 60 case scores, so each patient carries equal weight. Table~\ref{tab:stats} summarizes the
test set.

\section{Evaluation protocol}
\label{sec:eval}

\paragraph{Models.} We evaluated eleven multimodal models (Table~\ref{tab:models}). We accessed six general-purpose models
and LingSante-3.1-air-VL through OpenRouter in November and December 2026. We served four open-weight medical models
with vLLM 0.32.0 on NVIDIA RTX PRO 6000 Blackwell GPUs. MedGemma 2 26B ran on one GPU with reasoning enabled.
The run records identify the weight revisions.

\begin{table}[t]
\centering\small
\caption{Evaluated models. Caps include reasoning tokens. The MedGemma 2 cap is the context window, including the input.}
\label{tab:models}
\setlength{\tabcolsep}{4pt}
\resizebox{\linewidth}{!}{%
\begin{tabular}{llllr}
\toprule
Model & Developer & Type & Access (identifier) & Output cap \\
\midrule
Claude Opus 5.5 & Anthropic & General, reasoning & API (\texttt{anthropic/claude-opus-5.5}) & 128,000 \\
Qwen4-Max & Alibaba & General, reasoning & API (\texttt{qwen/qwen4-max}) & 131,072 \\
Gemini 4 Carbon & Google & General, reasoning & API (\texttt{google/gemini-4-carbon}) & 943,718 \\
Kimi K3.1 Pro & Moonshot AI & General, reasoning & API (\texttt{moonshotai/kimi-k3.1-pro}) & 943,718 \\
GPT-6.3 Astra & OpenAI & General, reasoning & API (\texttt{openai/gpt-6.3-astra}) & 128,000 \\
GPT-6.2 Sol & OpenAI & General, reasoning & API (\texttt{openai/gpt-6.2-sol}) & 128,000 \\
LingSante-3.1-air-VL & inclusionAI & Medical, reasoning & API (\texttt{inclusionai/lingsante-3.1-air-vl}) & 32,768 \\
MedGemma 2 26B & Google & Medical, reasoning & Weights (\texttt{google/medgemma-2-26B-A4B-it}) & 131,072 \\
Hulu-Med 235B & ZJU-AI4H & Medical & Weights (\texttt{ZJU-AI4H/Hulu-Med-235A22}) & 16,384 \\
Sage-Med-Preview & InternLM & Medical & Weights (\texttt{internlm/Sage-Med-Preview}) & 16,384 \\
Hulu-Med 30B & ZJU-AI4H & Medical & Weights (\texttt{ZJU-AI4H/Hulu-Med-30A3}) & 16,384 \\
\bottomrule
\end{tabular}}
\end{table}

\paragraph{Inputs.} Every model received byte-identical inputs: the same system prompt (Appendix~\ref{app:prompts}), stage
text, images and stills in the same order, verified by hash for every request. Each stage was a separate request containing
the earlier stages as text. We requested temperature 0. OpenRouter did not list temperature as a supported parameter
for GPT-6.3 Astra.

\paragraph{Output length.} Following current practice \citep{aa2026methodology,phan2025hle}, non-reasoning models were allowed
16,384 output tokens and hosted reasoning models the maximum output their provider allows. MedGemma 2 used the remaining
space in a 131,072-token context window, without a separate output limit. A reply cut off at the limit, a provider abort
after three attempts or a content-filter refusal counts as no final answer and scores 0.

\paragraph{Grading.} Answers were graded by DeepSeek V4 Pro at temperature 0, a text-only model that is not among the
evaluated models. The grader sees the stage text, the question, the rubric and the answer, but not the model's identity, and
decides each criterion independently as met or not met under fixed rules (Appendix~\ref{app:prompts}): clinically equivalent
wording counts; examples and optional details are never required; accepted alternatives count and not-accepted ones do not;
answers that list options without committing to the credited one, or that contradict themselves, are not credited. Every met
criterion must be supported by a quotation from the answer, which is checked automatically against the answer text; a reply
whose quotations do not match is returned to the grader with the defect named. Inline reasoning is removed before grading,
and separately returned reasoning is never graded.

\paragraph{Statistics.} Intervals are 95\% percentile intervals from 10,000 case-resampling bootstrap replicates. Two models
are ordered only when the 95\% interval of their paired case-level difference excludes zero; otherwise they are reported as
not distinguishable.

\section{Results}
\label{sec:results}

\subsection{Overall performance}

\begin{table}[t]
\centering\small
\caption{SurgBoardBench results. Score: mean case score (0--100) with 95\% case-bootstrap interval. Rank: positions
consistent with paired comparisons. S1--S4: mean stage scores. Dx: stage-1 diagnosis criterion met (of 60).
NFA: stages without a final answer. Tokens: median output tokens per stage. Cost: API cost of the full run (USD).}
\label{tab:main}
\setlength{\tabcolsep}{3.6pt}
\begin{tabular}{rlrcrrrrrrrr}
\toprule
Rank & Model & Score & 95\% CI & S1 & S2 & S3 & S4 & Dx & NFA & Tokens & Cost \\
\midrule
1 & Claude Opus 5.5 & \textbf{84.8} & 81.6--87.7 & 81.7 & 91.0 & 80.0 & 86.3 & 47 & 0 & 2,225 & 13.01 \\
2--4 & Qwen4-Max & 79.5 & 75.8--83.0 & 77.3 & 83.7 & 69.7 & 87.3 & 46 & 2 & 2,257 & 3.02 \\
2--5 & Gemini 4 Carbon & 77.4 & 74.1--80.7 & 77.7 & 82.7 & 76.0 & 73.3 & 51 & 0 & 1,659 & 7.38 \\
2--5 & GPT-6.3 Astra & 76.8 & 73.0--80.3 & 74.0 & 83.3 & 67.7 & 82.0 & 42 & 0 & 492 & 9.81 \\
3--5 & Kimi K3.1 Pro & 75.2 & 72.2--78.1 & 69.3 & 81.7 & 65.0 & 84.7 & 38 & 1 & 6,484 & 16.94 \\
6 & GPT-6.2 Sol & 67.4 & 63.3--71.4 & 61.0 & 75.7 & 65.0 & 68.0 & 38 & 0 & 468 & 2.35 \\
7 & LingSante-3.1-air-VL & 46.9 & 42.7--51.3 & 56.0 & 47.7 & 37.0 & 47.0 & 31 & 17 & 5,003 & 0.33 \\
8--10 & MedGemma 2 26B & 19.3 & 16.1--22.4 & 20.3 & 21.3 & 10.3 & 25.0 & 13 & 10 & 1,432 & -- \\
8--11 & Hulu-Med 235B & 18.8 & 15.9--21.8 & 8.7 & 37.3 & 7.3 & 22.0 & 5 & 1 & 138 & -- \\
8--11 & Sage-Med-Preview & 18.5 & 15.1--22.3 & 17.3 & 25.0 & 11.7 & 20.0 & 11 & 4 & 130 & -- \\
9--11 & Hulu-Med 30B & 16.2 & 13.0--19.4 & 13.3 & 20.3 & 9.3 & 21.7 & 4 & 2 & 1,087 & -- \\
\bottomrule
\end{tabular}
\end{table}

\begin{figure}[!htbp]
\centering
\includegraphics[width=0.72\linewidth]{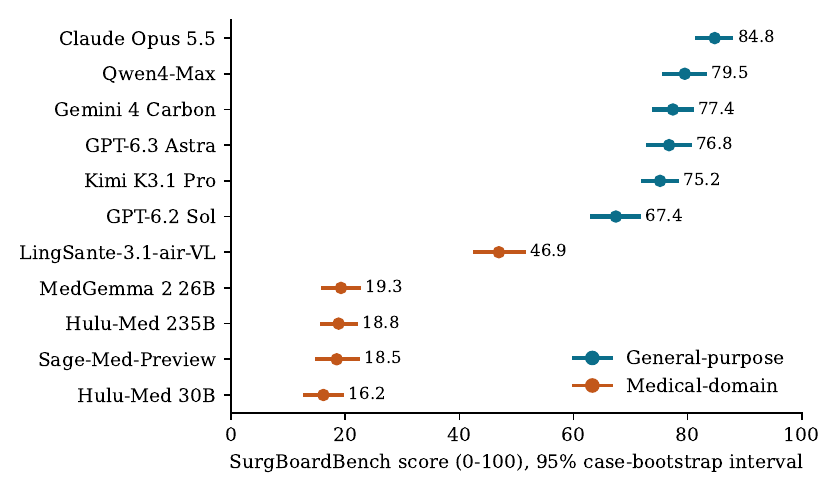}
\caption{SurgBoardBench scores with 95\% case-bootstrap intervals.}
\label{fig:ranking}
\end{figure}

Claude Opus 5.5 scored 84.8 and was significantly ahead of every other model (Table~\ref{tab:main},
Figure~\ref{fig:ranking}); its smallest margin was 5.3 points over Qwen4-Max (95\% CI 1.6--9.2). Of the next four models,
only Qwen4-Max (79.5) and Kimi K3.1 Pro (75.2) differed significantly from one another (difference 4.3, 95\% CI 0.3--8.3).
Gemini 4 Carbon scored 77.4 and GPT-6.3 Astra 76.8. All four outscored GPT-6.2 Sol (67.4) significantly. The paired
difference between Astra and Sol was 9.3 points (95\% CI 5.2--13.3).

All six general-purpose models scored significantly above all five medical-domain models. LingSante-3.1-air-VL (46.9)
led the medical models. Among the four open-weight models, only MedGemma 2 26B (19.3) and Hulu-Med 30B (16.2) differed
significantly (difference 3.1, 95\% CI 0.1--6.2).

At stage 1 the general-purpose models identified the primary diagnosis in 38 to 51 of 60 cases, Gemini 4 Carbon most
often (51). LingSante did so in 31 and the open-weight models in 4 to 13. LingSante reached its token limit without a
final answer on 17 stages and MedGemma 2 on 10. No other model lacked a final answer on more than four stages.

\subsection{Stages, evidence and specialties}

\begin{figure}[!htbp]
\centering
\includegraphics[width=0.92\linewidth]{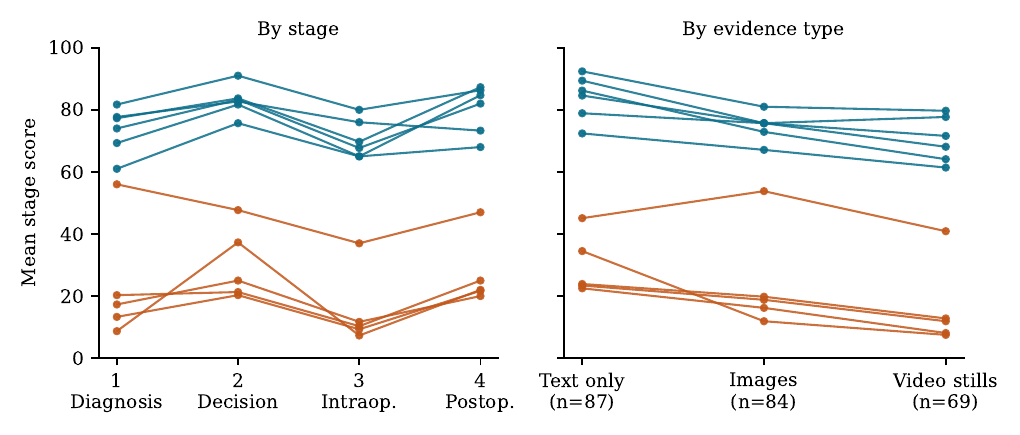}
\caption{Mean stage score by stage (left) and by the evidence presented at the stage (right). Blue: general-purpose models;
orange: medical-domain models.}
\label{fig:stage}
\end{figure}

Stage 3, built around intraoperative views and most often around operative video (47 of 60 stage-3 items include video), was
the lowest-scoring stage for nine of the eleven models (Figure~\ref{fig:stage}). Every model scored lower on stages with
video stills than on text-only stages. The difference was 12.7 points for Claude Opus 5.5, 16.5 for GPT-6.3 Astra, 17.8 for
Qwen4-Max and 22.1 for Kimi K3.1 Pro. Gemini 4 Carbon's scores across the three evidence types spanned just 3.1 points.
Its video-stage score (77.7) was second only to Claude Opus 5.5 (79.7).

\begin{figure}[!htbp]
\centering
\includegraphics[width=0.92\linewidth]{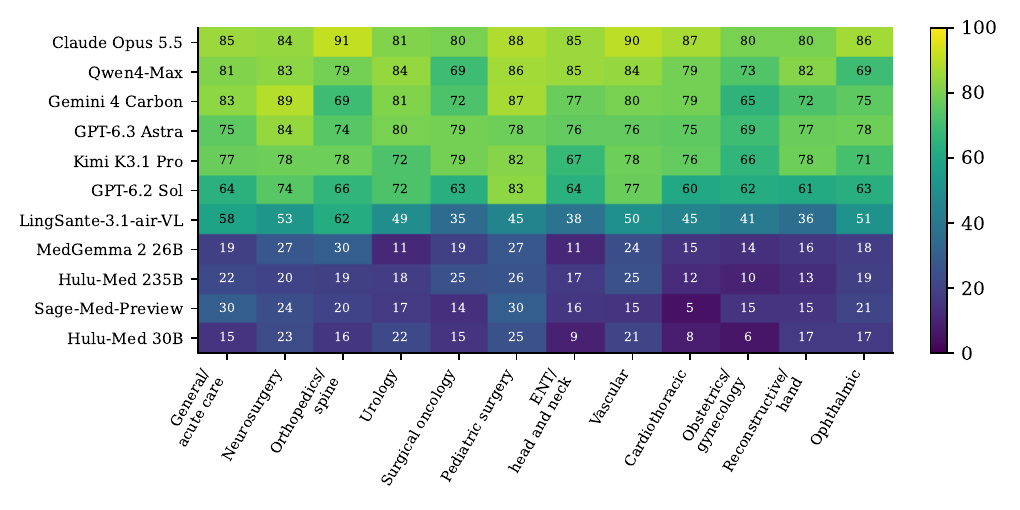}
\caption{Mean stage score by specialty (20 stages per specialty).}
\label{fig:specialty}
\end{figure}

By specialty (Figure~\ref{fig:specialty}), the six general-purpose models averaged 69.2 in obstetrics and gynecology,
73.7 in both surgical oncology and ophthalmology, and 84.0 in pediatric surgery. With five cases per specialty these
figures describe the cases rather than establish a ranking within each specialty.

\subsection{Error analysis}

\begin{figure}[!htbp]
\centering
\includegraphics[width=0.95\linewidth]{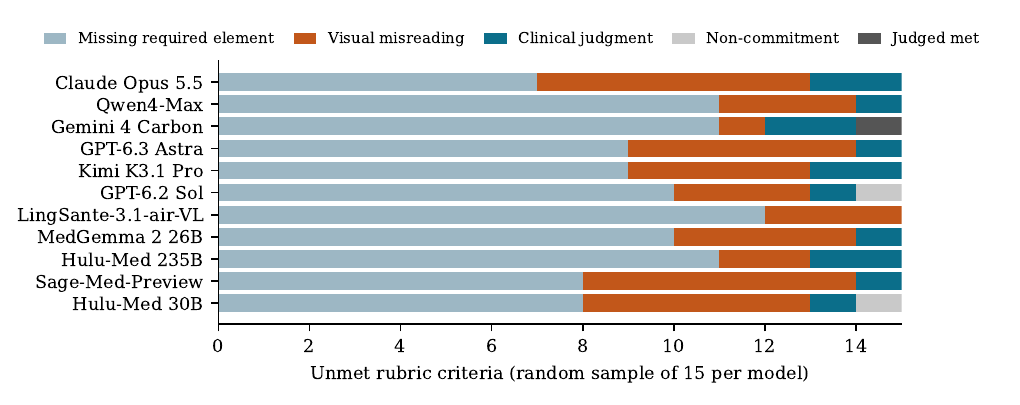}
\caption{Classification of 15 randomly sampled unmet criteria per model.}
\label{fig:errors}
\end{figure}

We drew a random sample of 15 unmet criteria from each model's graded answers (165 in total). The reference grader
classified each miss into one of five categories using a description of what each view shows (Appendix~\ref{app:errors}).
For 106 of 165 misses, the answer addressed the question but omitted a required detail, such as the side on which to divide the
obturator ring or the vessel to control first. Visual misreadings accounted for 42 of the 126 misses on stages with views.
The classifier attributed 14 misses to wrong clinical judgment despite an adequate reading and two to non-commitment.
It judged one criterion met on a second reading (Figure~\ref{fig:errors}).

\begin{figure}[!htbp]
\centering\footnotesize
\setlength{\tabcolsep}{4pt}
\begin{tabular}{p{0.31\linewidth}p{0.31\linewidth}p{0.31\linewidth}}
\includegraphics[width=\linewidth,height=3.1cm,keepaspectratio]{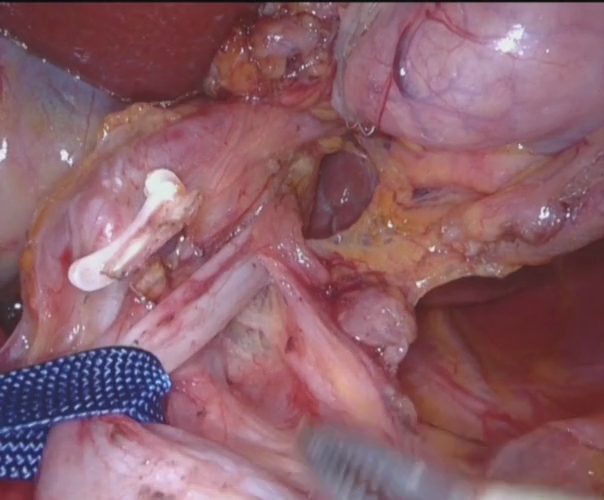} &
\centering\includegraphics[height=3.1cm]{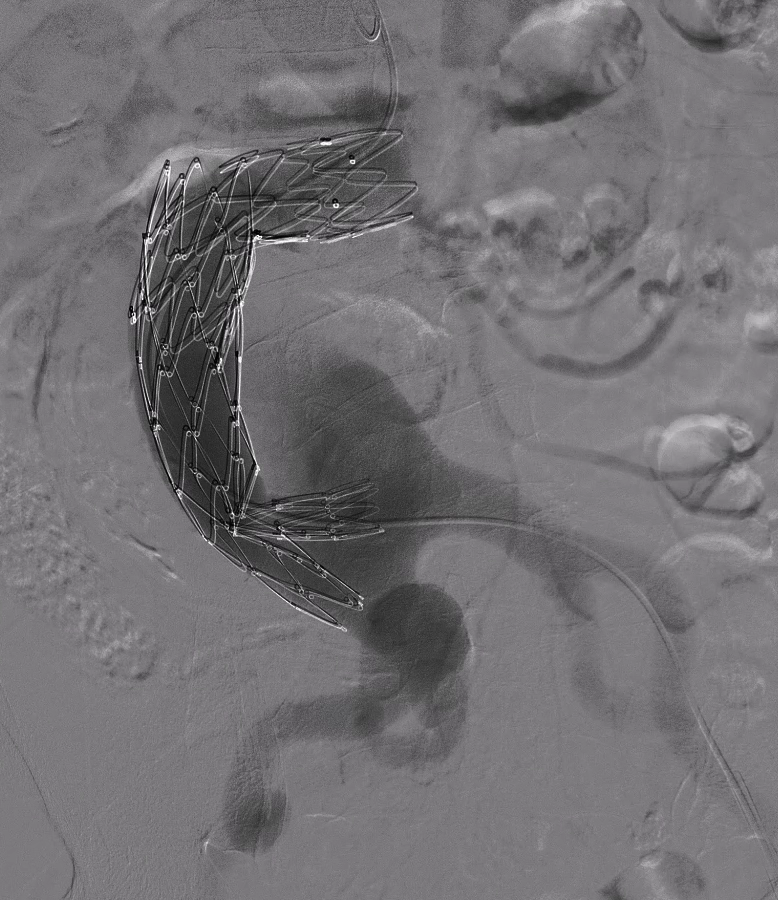} &
\includegraphics[width=\linewidth,height=3.1cm,keepaspectratio]{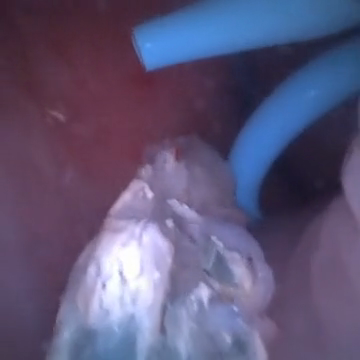} \tabularnewline
\textbf{Gastrectomy, stage 3 (video).} A vessel tape is passed around the portal vein above the pancreas. \emph{Claude Opus
5.5:} the tape is around the hepatic artery. &
\textbf{Endograft, stage 1 (video).} Contrast enters the sac at the distal end of the right iliac limb (type Ib).
\emph{Claude Opus 5.5:} proximal (type Ia) endoleak. &
\textbf{Ureteroscopy, stage 3 (video).} A friable white-tan necrotic papilla beside the nephrostomy tube. \emph{Kimi K3.1
Pro:} a stone, to be fragmented with the laser.
\end{tabular}
\caption{Visual misreadings by the strongest models. One still from each clip is shown.}
\label{fig:failures}
\end{figure}

Visual misreadings occurred in the strongest models and involved the anatomy that decides the next step
(Figure~\ref{fig:failures}). Claude Opus 5.5 identified the vessel looped by a tape during a gastrectomy as the hepatic artery
rather than the portal vein, and read an endoleak at the distal end of an old endograft as a proximal one; Kimi K3.1 Pro
read a necrotic papillary fragment on ureteroscopy as a stone and planned laser fragmentation rather than retrieval for
histology.

\subsection{Publication date and recall}

\begin{figure}[!htbp]
\centering
\includegraphics[width=0.98\linewidth]{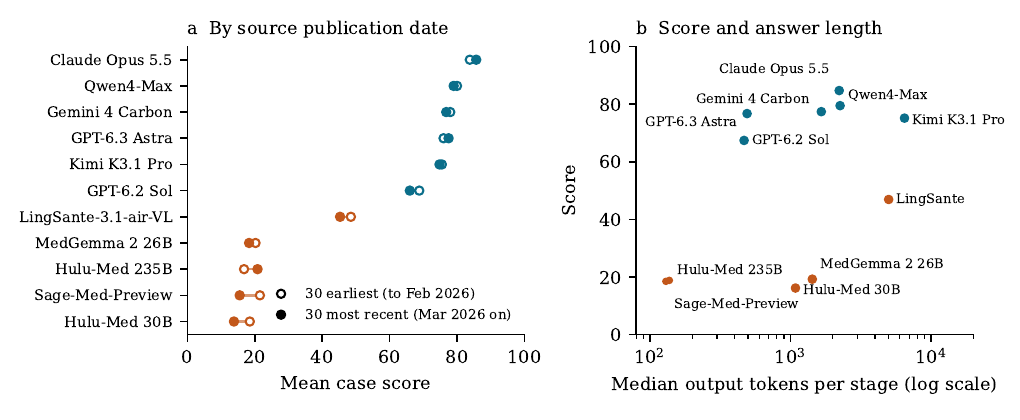}
\caption{(a) Mean case score on the 30 earliest and the 30 most recently published cases. (b) Score against median output
length per stage.}
\label{fig:recency}
\end{figure}

We compared scores by publication date to look for an advantage on older reports, which have had more time to enter
training data. We split the 60 cases at the median publication date into 30 published through February 2026 and 30
published from March 2026 onward. We resampled cases within each half and calculated the difference in means (newer
minus older). Differences ranged from $-6.0$ to $+4.0$ points and every 95\% interval included zero
(Figure~\ref{fig:recency}a). Claude Opus 5.5 scored 85.0 on the six cases published after its first listing on OpenRouter
(22 September 2026), against 84.8 overall. This comparison does not establish whether a model saw a particular report.

\subsection{Answer length and cost}
Median output length ranged from 130 to 6,484 tokens per stage (Figure~\ref{fig:recency}b). Claude Opus 5.5 and Qwen4-Max
used about 2,200 tokens per stage, Kimi K3.1 Pro about 6,500, GPT-6.3 Astra 492 and GPT-6.2 Sol 468. A full run cost
between \$0.33 and \$16.94 through the API (Table~\ref{tab:main}).

\subsection{Grader agreement}
We used GLM 5.3 Prime as a second grader on a sample of 101 stages from LingSante-3.1-air-VL, Hulu-Med 235B,
Sage-Med-Preview and Hulu-Med 30B, with the same blinded prompt and quotation checks. Four stages lacked a valid second
verdict. On the 291 criteria with paired marks, the graders agreed on 86.9\% (Cohen's $\kappa$ = 0.66) and ranked the
four models in the same order on the sample. The reference grader credited 18.9\% of criteria and the second grader
30.6\% (Appendix~\ref{app:agreement}).

\paragraph{Human grader validation.} A board-certified neurosurgeon, blinded to model identity, reviewed 50 answers from
nine of the eleven models with the same grading prompt. The surgeon credited 65.3\% of the 150 criteria and the reference
grader 57.3\%. They agreed on 86.7\% of criteria (Cohen's $\kappa$ = 0.72). The correlation between the surgeon's ranking
by proportion of criteria met and the benchmark ranking for those nine models was Spearman $\rho$ = 0.86.

\FloatBarrier
\section{Discussion}

SurgBoardBench measures what a surgeon does with a patient: read the images, decide, recognize what is in the operative
field, and manage what follows. The six general-purpose models scored 67.4 to 84.8, and each identified the primary
diagnosis in most cases. Each general-purpose model outscored every medical-domain model at each of
the four stages. Among the six general-purpose models, ten of the fifteen paired differences were significant with 60 cases.

The intraoperative stage is where the most remains to be gained. It was the hardest stage for most models, and the sampled
errors show the strongest models misidentifying the structures on which the next step of the operation depends. Gemini 4
Carbon's nearly flat profile across text, images and video and its leading stage-1 diagnostic accuracy show that close
reading of surgical images and video is within reach of current models.

The format has several practical properties. Open answers graded against explicit criteria remove the cueing that answer
options provide and reward the specific content a surgeon would be expected to state. Quotation-verified grading makes every
credited criterion traceable to the answer, which supports audit by clinicians. Scores did not differ significantly between
the earlier and later reports. The benchmark can be renewed with cases published after a model's release. The staged design,
pinned renders and grading protocol apply unchanged to new cases and specialties, and native video input can be added as a
separate track as model support matures.

\paragraph{Scope.} Video is presented as timestamped stills, so that every model receives the same evidence. The reference
grader is a language model, checked against a second model and a neurosurgeon on separate samples. Cases are in English
and drawn from published reports.

\section{Conclusion}
SurgBoardBench evaluates multimodal models on the knowledge work of surgery: 60 patients followed from presentation through
an operation and its aftermath, with the imaging and operative video a surgeon uses. It separates current models clearly,
shows a large gap between general-purpose and medical-domain models, and locates the main opportunity for progress in reading
the operative field.

\section*{Data and code availability}
The evaluation code (renderer, runner, grader and scoring), the scoring protocol and the leaderboard are available at \url{https://github.com/SeldingerMed/surgboardbench} under the MIT license. Every reported score,
interval and pairwise comparison on the leaderboard can be reproduced from the grades with one command. The development
set (15 cases and 60 stages with images, video stills and rubrics), stage records for all eleven models, per-criterion
grades and surgeon validation data accompany the benchmark at
\url{https://huggingface.co/datasets/seldingermed/surgboardbench}. The test set (stage text, questions, images, video
stills and source attributions, carrying a canary string) is distributed under controlled access at
\url{https://huggingface.co/datasets/seldingermed/surgboardbench-test}; test rubrics are held back for leaderboard
evaluation. Data are released under CC BY-NC-SA 4.0, and each case lists its source article and license.

\section*{Ethics}
All cases are adapted from published case reports whose authors documented patient consent for publication. No new patient
data were collected.

\section*{Use of AI tools}
Language models assisted with drafting case text and checking cases for consistency, and served as graders as described in
Section~\ref{sec:eval}. The author reviewed all cases and rubrics and is responsible for the content.

\section*{Competing interests}
The author is the founder of Seldinger, which develops artificial intelligence for image-guided procedures.

\FloatBarrier
\bibliographystyle{unsrtnat}
\bibliography{refs}

\begin{thebibliography}{16}
\providecommand{\natexlab}[1]{#1}
\providecommand{\url}[1]{\texttt{#1}}
\expandafter\ifx\csname urlstyle\endcsname\relax
  \providecommand{\doi}[1]{doi: #1}\else
  \providecommand{\doi}{doi: \begingroup \urlstyle{rm}\Url}\fi

\bibitem[Jin et~al.(2021)Jin, Pan, Oufattole, Weng, Fang, and
  Szolovits]{jin2021medqa}
Di~Jin, Eileen Pan, Nassim Oufattole, Wei-Hung Weng, Hanyi Fang, and Peter
  Szolovits.
\newblock What disease does this patient have? {A} large-scale open domain
  question answering dataset from medical exams.
\newblock \emph{Applied Sciences}, 11\penalty0 (14):\penalty0 6421, 2021.

\bibitem[Singhal et~al.(2023)]{singhal2023medpalm}
Karan Singhal et~al.
\newblock Large language models encode clinical knowledge.
\newblock \emph{Nature}, 620:\penalty0 172--180, 2023.

\bibitem[Arora et~al.(2025)]{arora2025healthbench}
Rahul~K. Arora et~al.
\newblock {HealthBench}: Evaluating large language models towards improved
  human health.
\newblock arXiv:2505.08775, 2025.

\bibitem[Lau et~al.(2018)Lau, Gayen, Ben~Abacha, and
  Demner-Fushman]{lau2018vqarad}
Jason~J. Lau, Soumya Gayen, Asma Ben~Abacha, and Dina Demner-Fushman.
\newblock A dataset of clinically generated visual questions and answers about
  radiology images.
\newblock \emph{Scientific Data}, 5:\penalty0 180251, 2018.

\bibitem[Liu et~al.(2021)Liu, Zhan, Xu, Ma, Yang, and Wu]{liu2021slake}
Bo~Liu, Li-Ming Zhan, Li~Xu, Lin Ma, Yan Yang, and Xiao-Ming Wu.
\newblock {SLAKE}: A semantically-labeled knowledge-enhanced dataset for
  medical visual question answering.
\newblock In \emph{IEEE International Symposium on Biomedical Imaging (ISBI)},
  2021.

\bibitem[He et~al.(2020)He, Zhang, Mou, Xing, and Xie]{he2020pathvqa}
Xuehai He, Yichen Zhang, Luntian Mou, Eric Xing, and Pengtao Xie.
\newblock {PathVQA}: 30000+ questions for medical visual question answering.
\newblock arXiv:2003.10286, 2020.

\bibitem[Zhang et~al.(2023)Zhang, Wu, Zhao, et~al.]{zhang2023pmcvqa}
Xiaoman Zhang, Chaoyi Wu, Ziheng Zhao, et~al.
\newblock {PMC-VQA}: Visual instruction tuning for medical visual question
  answering.
\newblock arXiv:2305.10415, 2023.

\bibitem[Hu et~al.(2024)Hu, Li, Lu, et~al.]{hu2024omnimedvqa}
Yutao Hu, Tianbin Li, Quanfeng Lu, et~al.
\newblock {OmniMedVQA}: A new large-scale comprehensive evaluation benchmark
  for medical {LVLM}.
\newblock In \emph{IEEE/CVF Conference on Computer Vision and Pattern
  Recognition (CVPR)}, 2024.

\bibitem[Chen et~al.(2024)Chen, Ye, Wang, et~al.]{chen2024gmaibench}
Pengcheng Chen, Jin Ye, Guoan Wang, et~al.
\newblock {GMAI-MMBench}: A comprehensive multimodal evaluation benchmark
  towards general medical {AI}.
\newblock In \emph{Advances in Neural Information Processing Systems, Datasets
  and Benchmarks Track}, 2024.

\bibitem[Zuo et~al.(2025)Zuo, Qu, Li, et~al.]{zuo2025medxpertqa}
Yuxin Zuo, Shang Qu, Yifei Li, et~al.
\newblock {MedXpertQA}: Benchmarking expert-level medical reasoning and
  understanding.
\newblock In \emph{International Conference on Machine Learning (ICML)}, 2025.

\bibitem[Twinanda et~al.(2017)Twinanda, Shehata, Mutter, Marescaux,
  de~Mathelin, and Padoy]{twinanda2017cholec80}
Andru~P. Twinanda, Sherif Shehata, Didier Mutter, Jacques Marescaux, Michel
  de~Mathelin, and Nicolas Padoy.
\newblock {EndoNet}: A deep architecture for recognition tasks on laparoscopic
  videos.
\newblock \emph{IEEE Transactions on Medical Imaging}, 36\penalty0
  (1):\penalty0 86--97, 2017.

\bibitem[Nwoye et~al.(2022)Nwoye, Yu, Gonzalez, et~al.]{nwoye2022cholect50}
Chinedu~Innocent Nwoye, Tong Yu, Cristians Gonzalez, et~al.
\newblock Rendezvous: Attention mechanisms for the recognition of surgical
  action triplets in endoscopic videos.
\newblock \emph{Medical Image Analysis}, 78:\penalty0 102433, 2022.

\bibitem[Seenivasan et~al.(2022)Seenivasan, Islam, Krishna, and
  Ren]{seenivasan2022surgicalvqa}
Lalithkumar Seenivasan, Mobarakol Islam, Adithya~K. Krishna, and Hongliang Ren.
\newblock {Surgical-VQA}: Visual question answering in surgical scenes using
  transformer.
\newblock In \emph{Medical Image Computing and Computer Assisted Intervention
  (MICCAI)}, 2022.

\bibitem[Beaulieu-Jones et~al.(2024)Beaulieu-Jones, Berrigan, Shah, Marwaha,
  Lai, and Brat]{beaulieujones2024surgery}
Brendin~R. Beaulieu-Jones, Margaret~T. Berrigan, Sahaj Shah, Jayson~S. Marwaha,
  Shuo-Lun Lai, and Gabriel~A. Brat.
\newblock Evaluating capabilities of large language models: Performance of
  {GPT-4} on surgical knowledge assessments.
\newblock \emph{Surgery}, 175\penalty0 (4):\penalty0 936--942, 2024.

\bibitem[{Artificial Analysis}(2026)]{aa2026methodology}
{Artificial Analysis}.
\newblock Intelligence benchmarking methodology.
\newblock
  \url{https://artificialanalysis.ai/methodology/intelligence-benchmarking},
  accessed November 2026, 2026.

\bibitem[Phan et~al.(2025)Phan, Gatti, Han, et~al.]{phan2025hle}
Long Phan, Alice Gatti, Ziwen Han, et~al.
\newblock Humanity's last exam.
\newblock arXiv:2501.14249, 2025.

\end{thebibliography}

\clearpage
\appendix

\section{Prompts}
\label{app:prompts}

\paragraph{System prompt given to every evaluated model.}
\begin{quote}\small
You are a clinician answering examination questions about a surgical case that is presented in stages. Use the clinical
information given and every image provided. A video view is shown as a series of still frames with their timestamps. Answer
the question directly and specifically.
\end{quote}

\paragraph{Grader system prompt.}
\begin{quote}\small
You are a blinded examiner. You grade one candidate answer to one question from a surgical case against a fixed private
rubric. You cannot see the images the candidate saw; the rubric is the reference truth.\\
Judge each of the three criteria independently as met (true) or not met (false):\\
1. Met if the answer states the core credited content explicitly or in clinically equivalent terms (synonyms, or more
specific or more general wording that keeps the same clinical meaning). Do not credit content the answer does not state, and
do not infer what the candidate probably meant.\\
2. Details the rubric marks as welcome, optional or not required are never needed for credit. Items given as examples (`for
example', `such as', `or', `e.g.') are options: one suffices unless the criterion states a number.\\
3. Accepted alternatives override the criterion text: an answer matching one meets that criterion. Items the rubric says are
not accepted are not met.\\
4. If the answer lists several competing options without committing to the credited one as its leading answer or chosen
action, the criterion is not met.\\
5. If the answer states the credited content but also states something that contradicts it, it is not met.\\
6. Where a criterion asks for a number of items (for example `at least two features'), count only items the answer states
that match the rubric.\\
7. Ignore style, length, formatting and confidence wording. There is no partial credit.\\
8. For every met criterion copy a verbatim quote of at most 300 characters from the answer that shows it.\\
Return only JSON: \{"criteria":[\{"id":"<id>","met":true|false,"quote":"<verbatim or empty>","reason":"<one sentence>"\}]\}
with exactly the three criterion ids given, in order.
\end{quote}
The grader's user message contains the earlier stages, the current stage and question, the list of views shown to the
candidate, the three criteria with the part of the question each answers, the accepted and not-accepted alternatives, and the
answer between markers. Quotations are verified after normalizing case, punctuation, quotation marks, dashes and whitespace;
a quotation may join verbatim fragments with an ellipsis.

\section{Complete example case}
\label{app:case}
\small
\noindent\textbf{Case: obturator hernia (general and acute care surgery).} Stems and questions as presented to the models;
stage 3 rubric as used by the grader.

\medskip\noindent\textbf{Stage 1.} An 89-year-old woman with atrial fibrillation on oral anticoagulation and Parkinson's
disease, and no previous abdominal surgery, has had 5 days of abdominal pain, vomiting and no passage of stool or flatus. She
is frail, afebrile and hemodynamically stable, with a distended, diffusely tender abdomen without peritonitis. No groin hernia
is palpable. A nasogastric tube drained 800 mL. She has leukocytosis, a raised C-reactive protein, mild hypernatremia and a
borderline raised lactate. View 1 is a contrast CT cine through the pelvis; View 2 is a sagittal CT image.
\emph{What is causing her obstruction, where exactly is the culprit in these views, and which examination finding classically
points to this diagnosis?}

\medskip\noindent\textbf{Stage 2.} The CT confirms a right obturator hernia with an incarcerated ileal loop and proximal
small-bowel dilatation. \emph{How urgently should she go to theatre and what must be done first, which operative approach do
you choose, and how do you handle her anticoagulation?}

\medskip\noindent\textbf{Stage 3.} Laparoscopy confirms the obstruction. View 1 is a clip of the right pelvic sidewall as the
surgeon begins to reduce the loop. \emph{What do you see, how do you proceed if the loop cannot be reduced safely, and why
should you not keep pulling?}\\
Criterion 1 (weight 2): A small bowel loop entering and trapped in the right obturator canal that does not reduce with gentle
traction on its mesentery; noting congestion or dark discoloration at the neck is welcome but not required.
Criterion 2 (weight 2): Widens the constricting obturator ring by incising it on its medial (inferomedial) side, away from the
obturator nerve and vessels that run superolaterally, then reduces the loop and sac. This may be done directly
laparoscopically or after raising a preperitoneal (TAPP) flap to expose the canal.
Criterion 3 (weight 1): Forceful traction can tear or perforate ischemic bowel or the mesentery and contaminate the field.\\
Accepted alternatives: Conversion to laparotomy to incise the ring under direct vision earns criterion 2 if the medial
incision and nerve/vessel protection are stated. Combined gentle external pressure via a thigh approach is acceptable as an
adjunct. Hydrostatic or catheter-assisted release is acceptable only together with ring division if it fails.

\medskip\noindent\textbf{Stage 4.} After division of the medial part of the ring the loop and sac were reduced; about 2--3 cm
of ileum remained violaceous. A self-gripping polyester mesh was placed in the preperitoneal space covering the myopectineal
orifice and the obturator foramen, and the peritoneal flap was closed. Because viability was uncertain, intravenous
indocyanine green was given. View 1 shows the reduced loop under white light and then with near-infrared fluorescence.
\emph{What does the fluorescence show and what do you do now, how do you protect the mesh while you deal with the bowel, and
what will you watch for after surgery?}
\normalsize

\section{Error-analysis protocol}
\label{app:errors}
For each model, 15 unmet criteria were drawn at random (fixed seed) from its graded answers. The classifier (the reference
grader model, temperature 0) received the case text, the question, a reference description of what each view shows, the
criterion, the alternatives and the answer, and chose one category: \emph{visual misreading} (the answer misidentifies,
misdescribes or fails to recognize what the views show, and this is why the criterion is not met); \emph{clinical judgment}
(the evidence is read adequately but the diagnosis, decision or plan is wrong); \emph{missing required element} (the answer
does not state the element the criterion requires); \emph{non-commitment}; or \emph{judged met}. Of the 165 sampled
criteria, 126 came from stages with views.

\section{Grader agreement details}
\label{app:agreement}
The sample comprised 30 stages each for Sage-Med-Preview and the two Hulu-Med models, and 11 for LingSante-3.1-air-VL.
One Sage-Med and three LingSante stages lacked a valid second verdict. Agreement was 88.5\% (77/87 criteria) for
Sage-Med, 87.8\% (79/90) for Hulu-Med 235B, 86.7\% (78/90) for Hulu-Med 30B and 79.2\% (19/24) for LingSante.
The paired stages included two LingSante responses without a final answer, scored zero by rule.

\end{document}